\pdfoutput=1
\documentclass[11pt]{article}
\usepackage[T1]{fontenc}
\usepackage{lmodern,microtype}
\usepackage[margin=1in]{geometry}
\usepackage{setspace}
\usepackage{amsmath,amssymb,booktabs,tabularx,array}
\usepackage{graphicx,tikz}
\usepackage[section]{placeins}
\usepackage{needspace}

\newtheorem{theorem}{Theorem}
\newtheorem{problem}{Problem}
\usepackage{xcolor}
\definecolor{meInk}{HTML}{28374B}
\definecolor{meBlue}{HTML}{3867A3}
\definecolor{meGreen}{HTML}{287D70}
\definecolor{mePurple}{HTML}{795B9F}
\definecolor{meAmber}{HTML}{996525}
\definecolor{meRed}{HTML}{AF5264}
\definecolor{meSky}{HTML}{F0F5FC}
\definecolor{meMint}{HTML}{ECF7F2}
\definecolor{meLavender}{HTML}{F4F0FA}
\definecolor{mePeach}{HTML}{FCF4E8}
\definecolor{meBackground}{HTML}{F8FAFC}
\usetikzlibrary{arrows.meta,positioning,fit}
\usepackage[numbers,sort&compress]{natbib}
\usepackage[colorlinks=true,linkcolor=blue,citecolor=blue,urlcolor=blue]{hyperref}
\newcommand{\code}[1]{\texttt{#1}}
\title{SEEK-MATH: Engineering Long-Term Mathematical Research with Humans and AI}
\author{Mingshuo Liu\thanks{Equal contribution. Co-first authors are listed in alphabetical order by last name.}
\and Xiangwei Peng\footnotemark[1]
\and Tianhao Wang\footnotemark[1]
\and Xiaokang Wang\footnotemark[1]
\end{tabular}\\[0.35em]\begin{tabular}[t]{c}
Xu Zhuang
\and Lihua Lei
\and Lu Tian\thanks{Corresponding author: \href{mailto:lutian@stanford.edu}{lutian@stanford.edu}}}
\date{%
  \vspace{-0.2em}
  \begin{center}
    \raisebox{-0.5\height}{\includegraphics[height=0.60cm]{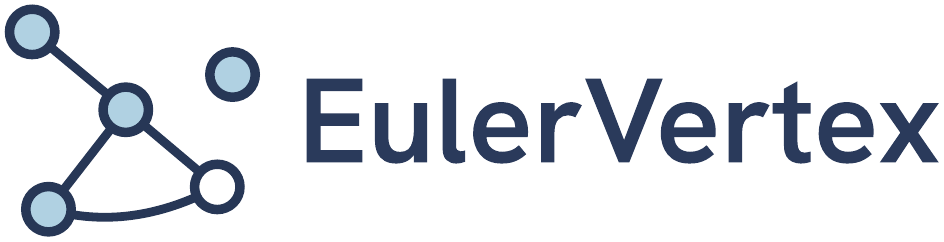}}%
    \hspace{1.6em}%
    \raisebox{-0.5\height}{\includegraphics[height=0.58cm]{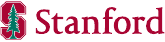}}%
    \hspace{1.6em}%
    \raisebox{-0.5\height}{\includegraphics[height=0.40cm]{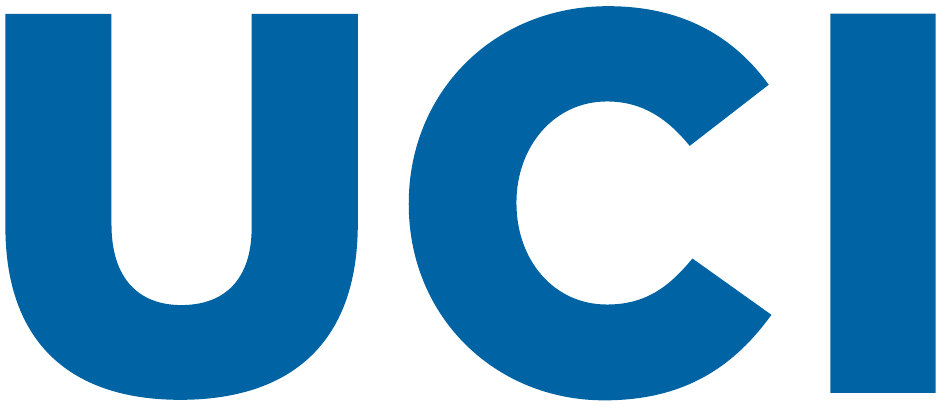}}%
    \hspace{1.6em}%
    \raisebox{-0.5\height}{\includegraphics[height=0.45cm]{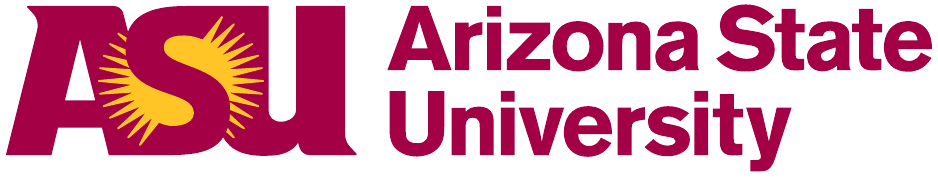}}%
  \end{center}
  \vspace{0.2em}
}
\begin{document}
\maketitle

\begin{abstract}
AI agents can now prove hard theorems and find new constructions, but
most are built to solve a single, fixed problem. Mathematical research
runs for weeks or months: attempts fail, lemmas are shared and revised, and
keeping track of what is established, what was tried, and what a
revision affects becomes the main difficulty. We introduce SEEK
(Science Exploration Engine Kernel), which applies software engineering
principles to long-term research by humans and AI agents, and SEEK-MATH,
its open-source implementation for mathematics.

SEEK-MATH atomizes two things. Its ontology makes each claim,
definition, assumption, idea, and proof attempt a separate versioned
object with typed links. A statement acts as an interface and its proof
as an implementation, so a new proof leaves dependent results
untouched, while a changed statement is traced to every result that
uses it. Agent work is split into small steps, each on one target in a
fresh session, and fixed rules choose what runs next and check each
report. We apply SEEK-MATH to two projects: a human-guided
classification in geometric analysis, extended four times into a
59-page manuscript, and a 32-day largely autonomous project in which
agents switched routes and reused results to prove a new
$\alpha$-Einstein existence theorem.
\end{abstract}

\section{Introduction}
\label{sec:introduction}
AI systems can now prove hard theorems and have even settled some open
problems. Leading laboratories have applied powerful models, large compute
budgets, and coordinated agents to difficult problems
\citep{hubert2026alphaproof,achim2025aristotle,romeraparedes2024funsearch,feng2026,tsoukalas2026formal},
and capable coding agents now run on individual researchers' own
computers. Most of these systems, however, are built to solve a single,
fixed problem. A research project is different: it runs for weeks or months, its
goals change as the picture becomes clearer, and its results are reused
and revised along the way. This raises a practical question: can a
mathematician working with existing AI agents sustain progress on such
a project?

Mathematical research rarely moves in a straight line from question to
proof. A proof attempt can fail without the claim being false, and the
failure often shows what the next attempt needs. Two approaches may rely
on the same intermediate lemma, and strengthening that lemma's
hypotheses can invalidate results proved weeks earlier. Today this work
is scattered across manuscripts, notes, and chat logs. A finished paper
records the argument that worked, not the dead ends behind it, and a
chat log may contain a useful idea without saying which lemma it was
meant for. An agent starting a new session sees the theorem, but not
which approaches have failed, which lemmas are accepted, or whether a
definition has changed. Longer context windows do not solve this: the
record has to persist outside any single conversation.

Software engineering has long faced a similar problem. Large programs
are built by many people over long periods, and they stay manageable
because code is split into small units with explicit interfaces, every
change is versioned, and automated checks run on each change
\citep{parnas1972,meyer1992contract,winters2020swe}. Inspired by these ideas, we introduce SEEK
(Science Exploration Engine Kernel), which applies this practice to
long-term research by humans and AI agents, and SEEK-MATH, its
open-source implementation for mathematics. SEEK-MATH atomizes two
things: the mathematical content of a project, and the agent work done
on it. Between these units, it applies deterministic rules wherever
possible.

The \emph{mathematical ontology} splits a project into claims, definitions,
assumptions, ideas, and proof attempts, each stored as a separate object
with its own identity, typed links to other objects, and a version
history. The split even goes below the level of a lemma: a statement is
versioned separately from its proof, an assumption is its own object
rather than a line inside a theorem, and every proof attempt, including
a failed one, is kept as a record attached to its target. This fine division is what makes revisions manageable. A statement acts as an
interface and a proof as one implementation of it
\citep{parnas1972,meyer1992contract}. Replacing a proof leaves the
results that use the same statement unaffected and unchanged, whereas a change to the
statement or to one of its assumptions can be traced along declared links to the results that must be rechecked.

\emph{Research orchestration} atomizes agent work in the same way. Each
step is one stage (counterexample search, planning, proof, or
verification) on one target, run in a fresh agent session that receives
only the objects the target needs. Small steps keep each task narrow and
its context focused, and they let steps run in parallel, go to different
models, and be checked by a verifier that has not seen how the proof was
produced. Between steps, a software controller applies fixed rules: it
selects the next target in dependency order, checks each returned
report, and records every verdict and approval against the exact version
examined. The agents do the mathematics, the controller keeps the record, and the researcher decides what is accepted.

We report two research projects carried out with SEEK-MATH. In the first, a
single researcher guided an open-ended investigation in geometric
analysis and extended its goal four times, each time building on
results already accepted. The project accumulated 107 recorded results
and produced a 59-page classification of collapsing locally conformally
flat manifolds of constant scalar curvature in dimensions~3 and~4. When ordinary Codex was given the same researcher prompts without SEEK-MATH, it produced some partial arguments but left several global claims dependent on unproved assumptions. In the second,
two collaborators ran a largely autonomous 32-day project in geometric
flows. When the flow-based route stalled, the agent set aside more than
a hundred accepted results and switched to an elliptic method, which
proved the existence of $\alpha$-Einstein metrics in every cohomology
class on compact hyperbolic 3-manifolds. Ideas and results from that
route then completed the original flow proof.

Recent work approaches AI for mathematics from several directions.
AlphaProof, Aristotle, Aletheia, QED, and ProofCouncil generate and
check proofs for target problems
\citep{hubert2026alphaproof,achim2025aristotle,feng2026,an2026qed,schmitt2026proofcouncil}.
Danus, Euler, RMA, and the AI co-mathematician keep research state,
dependency graphs, or workspaces across steps
\citep{liu2026danus,chen2026,zhao2026rmav2,zheng2026comathematician},
and OMDoc and Lean Blueprint represent mathematical objects and their
dependencies \citep{kohlhase2006,massot2025blueprint}. One main difference of SEEK-MATH lies in how finely it divides both the research and the agent work, and in how much it leaves to fixed rules rather than to agents: statements are versioned separately from proofs, every attempt is kept as a record, and acceptance is bound to the exact version examined. Section~\ref{sec:related} gives a detailed comparison.

The main contributions of this paper include:
\begin{enumerate}
    \item \textbf{Software-engineering practice for mathematical research.}
    We treat a research project as an engineering project and borrow ideas from software engineering. For example, a statement
    is an interface and a proof is one implementation of it,
    counterexample search plays the role of testing, failed attempts
    are recorded rather than discarded, and every check or approval
    applies only to the version examined.

    \item \textbf{Mathematical ontology and atomization.}
We define an ontology for mathematical research: four kinds of objects
(claims, definitions and assumptions, ideas, and proof attempts) and
nine typed relations between them. Under this ontology, a project is
split below the level of a lemma, so that every assumption and every
attempt, including a failed one, is an object of its own, and a
statement is versioned separately from its proof. Each object changes
state only through a small, fixed set of operations.

    \item \textbf{Atomized agent orchestration with deterministic rules.} Agent work is split into small steps, each handling one stage of work on one target in a fresh session with only the context it needs. Fixed rules connect different steps, choose the next target and check each report.

    \item \textbf{An open-source implementation.}
    SEEK-MATH can work with Claude Code, Codex, and Antigravity, and its
    domain-neutral kernel architecture can be extended to other  fields.\footnote{\url{https://github.com/EulerVertex-opensource/SEEK}.}

    \item \textbf{Two research-scale case studies.}  A human-guided project that extended its goal four times and
    produced a 59-page classification in geometric analysis, and a
    32-day largely autonomous project in which agents switched from a
    stalled flow route to an elliptic method, proved a new
    $\alpha$-Einstein existence theorem, and reused those results to
    complete the flow proof.
\end{enumerate}

Section~\ref{sec:motivation} derives design requirements from how a
mathematical investigation unfolds. Section~\ref{sec:principles}
introduces the mathematical ontology, and
Section~\ref{sec:implementation} the research orchestration built on it,
including its implementation. Section~\ref{sec:research-outcomes}
reports two case studies, Section~\ref{sec:related} discusses related
work, and Section~\ref{sec:discussion} returns to our opening question
and states the paper's limits. The Appendix gives the full schema and
the default rules.

\section{From Research Practice to Design Requirements}
\label{sec:motivation}

\begin{figure}[!htbp]
\centering
\includegraphics[width=\linewidth]{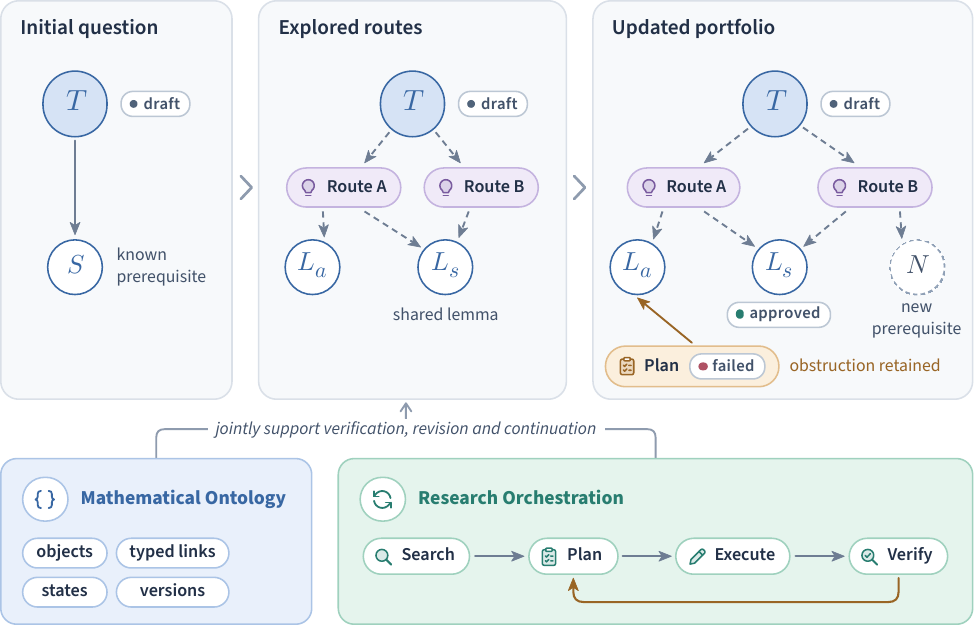}
\caption{Snapshots of a continuing investigation. Alternative routes, a
shared lemma, a failed Plan, and a new prerequisite emerge while the
target stays open. Solid links show existing prerequisites; dashed links
show proposals. The mathematical ontology and research orchestration together
support verification, revision, and continuation.}
\label{fig:overview}
\end{figure}

The difficulty in long-term research lies in  how the steps accumulate rather than in any single step. To make this concrete, we follow one
hypothetical project through the three snapshots of
Figure~\ref{fig:overview} and note, at each stage, what a system
supporting it must provide. This mirrors how mathematicians work and collaborate on a large project.

\textbf{A question becomes a network.}
Consider the following scenario. A mathematician asks an AI agent to explore an open conjecture $T$,
which is known to rest on an earlier result $S$. The agent may not be able to prove
$T$ directly, but it proposes two possible routes. Route~A reduces $T$ to lemmas
$L_a$ and $L_s$; Route~B takes a different approach but also needs the same
$L_s$. After a few sessions, the project is no longer one problem
statement but a network of claims, approaches, and partial results, and
later work must be able to refer to any one of them precisely. This
gives a first requirement: \emph{claims, definitions, assumptions, and
ideas are separate objects with typed links to one another} (R1).

\textbf{Failures carry information.}
The network grows through failures as well as successes. Working on
Route~A, the agent attempts $L_a$ and stalls on an inequality it cannot
prove. The attempt has failed, while $L_a$ may still be true, and the
failure can still provide useful and reusable information. It can tell us where the argument broke, and what a next attempt would need. If this is lost, a later session may walk into
the same dead end. Hence \emph{each attempt is recorded on its own, and
its failure leaves the target open rather than refuting it} (R2).

\textbf{Success can change what others rely on.}
Meanwhile, $L_s$ is proved and accepted, and both routes begin to rely
on it. A closer check later finds a gap that can be closed only under a
stronger assumption, and $L_s$ is restated in that stronger form. Since both routes cite $L_s$, both uses
must be reconsidered. Suppose Route~A applies $L_s$ in a setting where the
stronger assumption already holds, but Route~B does not, and the
assumption becomes a new prerequisite $N$ for Route~B. By contrast, if the agent
instead found a simpler proof of the original statement, nothing downstream would have changed. What is left is to check the new proof. In software terms, the statement of $L_s$ is an interface and its proof is an implementation. Telling these two kinds of change apart
requires that \emph{statements and proofs are versioned separately, and
a change to a statement can be traced to the results that use it} (R3).

\textbf{The work itself must be divided.}
So far we have asked what the project must remember and inherit. A second set of
requirements concerns how the work on it is carried out. By this point,
the record holds two routes, a failed attempt, a revised lemma, and a
new prerequisite, which is already more than one session can usefully
hold in context. Next, if the same agent that proved $L_s$ is also asked to check it, it tends to confirm its own reasoning
\citep{huang2024selfcorrect}. Both problems call for splitting the work so that \emph{each step handles one stage on one target, receives only
the context that target needs, and is checked by a separate session}
(R4). Once the work is divided this way, many decisions between steps,
such as whether $N$ must be proved before Route~B resumes, or whether
the approval of $L_s$ still matches its current version, no longer
require mathematical judgment. They can be made by software:
\emph{decisions between steps follow fixed rules wherever possible}
(R5).

\textbf{The project outlives the session.}
Eventually the session ends, with $L_s$ accepted in its revised form,
$L_a$ open with a recorded obstruction, and $N$ and $T$ still
unresolved. The next day a collaborator, or a different model, picks up
the project. They need to see exactly this state, without reading the
previous chat log: \emph{any session or researcher can resume from the
recorded state alone} (R6).

The six requirements fall into two groups. R1--R3 concern what the
project must remember, and Section~\ref{sec:principles} answers them
with a \emph{mathematical ontology}. R4--R6 concern how the work is carried
out, and Section~\ref{sec:implementation} answers them with
\emph{research orchestration}.

\section{Mathematical Ontology and Atomization}
\label{sec:principles}

The first three requirements of Section~\ref{sec:motivation} motivate
what a project must record: its claims and how they connect (R1), its
attempts, including both successful and failed ones (R2), and enough history to tell a new
proof from a changed statement (R3). This section describes how
SEEK-MATH records these, continuing with the project of
Section~\ref{sec:motivation}. How the records are produced, checked,
and passed on is the focus of Section~\ref{sec:implementation}.

\subsection{Four Kinds of Objects}
\label{sec:ontology}

SEEK-MATH gives a separate identity to every unit of a project that may
need to be cited, checked, revised, or reused on its own. We call this
\emph{research-object atomization}. Four families of objects cover these
units (Table~\ref{tab:objects}). An \emph{Asset} is a stated claim,
result, or construction, such as a theorem, lemma, conjecture, or
example. Its type says what role the claim plays, not whether it has
been proved. A \emph{Declaration} is a definition, assumption, or
convention. An \emph{Idea} is a possible approach, question, or
observation. A \emph{Plan} is a concrete attempt on one Asset, with its
proposed steps and the argument or obstruction it produced.

In the project of Section~\ref{sec:motivation}, the conjecture $T$, the
earlier result $S$, the lemmas $L_a$ and $L_s$, and the new prerequisite
$N$ are Assets. Routes~A and~B are Ideas. The stronger assumption under
which $L_s$ was finally proved is a Declaration, and the attempts on
$L_a$ and $L_s$ are Plans, one failed and one succeeded.

Two choices in this split matter most. First, attempts are kept apart
from the claims they target. The failed Plan on $L_a$ records where the
argument broke, but $L_a$ itself is untouched and stays open. Only an
accepted counterexample, which is itself an Asset, can retire a claim. Second, assumptions are objects of their own rather than lines inside a
theorem. When the assumption of $L_s$ was strengthened, the change
happened to one Declaration, and every result that uses it can be found
from there. Objects are split by their roles during mathematical research, not by length: a
long proof remains one proof and is not broken into individual
inference steps. Treating statements and definitions as separate
objects has precedents in mathematical knowledge representation
\citep{gruber1993,kohlhase2006}. SEEK-MATH extends the same treatment to
ideas and attempts, so that the exploratory side of a project is
recorded as carefully as its results. Results taken from the literature are kept apart, in a \emph{Library},
together with their sources. When a project uses one, it is copied in
as a local Asset or Declaration that records which Library entry it
came from, so that local changes never alter the original.

\begin{table}[!htbp]
\centering\small
\caption{The four object families. Each family plays a different
mathematical role. An object's state shows where it stands; for a Plan,
the state is the outcome of the attempt.}
\label{tab:objects}
\begin{tabularx}{\linewidth}{@{}>{\raggedright\arraybackslash}p{0.16\linewidth}>{\raggedright\arraybackslash}X>{\raggedright\arraybackslash}X@{}}
\toprule
Family & Mathematical role & Representative states \\
\midrule
Asset & A stated claim, result, or construction & draft, approved, deprecated \\
Declaration & A definition, assumption, or convention & draft, approved, deprecated \\
Idea & A possible approach, question, or observation & draft, resolved, obstructed \\
Plan & An attempt on a specified Asset & pending, succeeded, failed, abandoned \\
\bottomrule
\end{tabularx}
\end{table}

\subsection{Links, States, and Versions}
\label{sec:contracts}

\begin{figure}[!htbp]
\centering
\includegraphics[width=\linewidth]{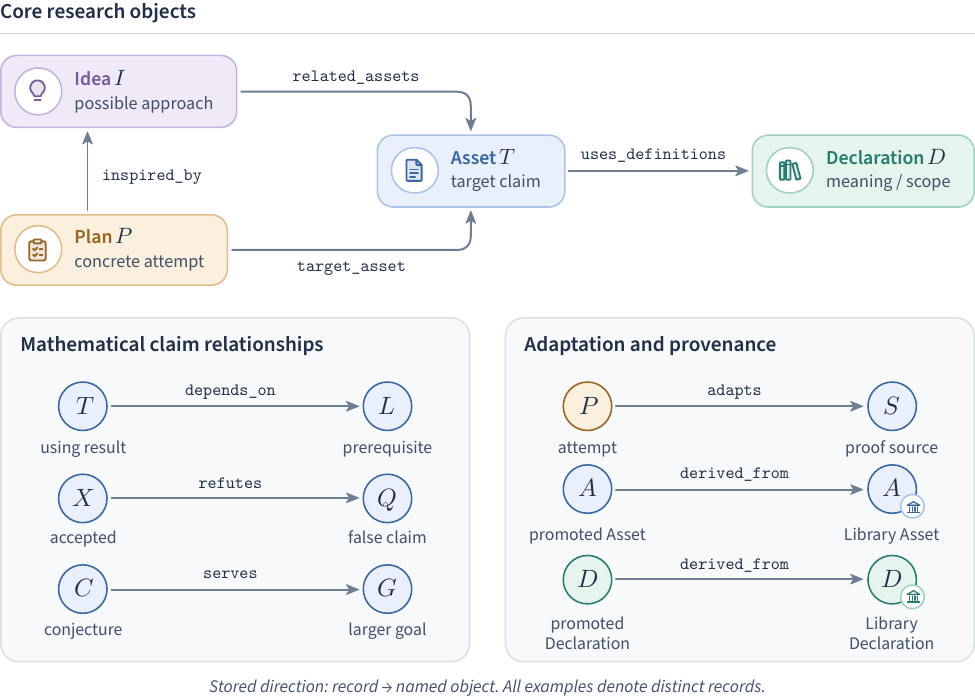}
\caption{The nine typed relations among the four object families. Each
arrow points from the object that stores the reference to the object it
names. In the Library examples, a promoted Asset or Declaration points
to the Library entry it was taken from.}
\label{fig:ontology}
\end{figure}

Once a project is split into separate objects, the next step is to
record how they are connected. SEEK-MATH stores each connection as a typed link
from one object to another, so that the structure of a project can be
read directly from its record. In Route~A, the reduction of $T$ to $L_a$
and $L_s$ is stored as two \code{depends\_on} links from $T$, and the
stronger assumption of $L_s$ as a \code{uses\_definitions} link from
$L_s$ to that Declaration. The failed attempt on $L_a$ is linked to its
target through \code{target\_asset} and to the Route~A Idea it came from
through \code{inspired\_by}. From these links alone, a later session can
tell that Route~A is waiting on $L_a$, which has been tried once
without success. Furthermore, $L_s$ now rests on an assumption that Route~B
has yet to establish. The other five relations connect an Idea to the
results it concerns, a counterexample to the claim it refutes, a
conjecture to the larger goal it serves, an attempt to a proof it
adapts, and a local result to the Library entry it was taken from.
Figure~\ref{fig:ontology} shows all nine, and Appendix~\ref{app:schema}
gives their exact directions.

Links tell how objects are related, while states say where each one stands.
SEEK-MATH keeps the state of a claim apart from the outcomes of the
attempts on it. When the Plan on $L_s$ first succeeded, it produced a
proof, but $L_s$ remained a draft, since no one had yet checked that
proof or decided to rely on it. When the Plan on $L_a$ failed, $L_a$ did
not change at all. Checking and acceptance are kept apart in the same
way. A \emph{verdict} records a verifier's conclusion about one proof,
and an \emph{approval} records the project's decision to use the result
in later work. A proof can therefore be confirmed without yet being
approved, for example while the researcher is still reading it.
Section~\ref{sec:implementation} describes how verdicts and approvals
are produced.

Both kinds of record refer to exact versions. Every Asset keeps a
history in which its statement and its proof are tracked separately. A
verdict names the proof version it examined, and an approval stores
digests of the statement and the content it accepted. When $L_s$ was
restated under the stronger assumption, its earlier approval pointed to
a statement that no longer existed, so SEEK-MATH treated it as void.
Had only the proof been replaced, the approval would have been voided
as well, but the statement digest would have stayed the same. The next
subsection turns on the difference between these two cases.

\subsection{Revision: Statements as Interfaces}
\label{sec:integration}
\label{sec:interfaces}

Most mathematicians know the uneasy moment when a lemma used weeks ago
turns out to need a stronger hypothesis. The lemma is still true in its
new form, but every argument that relies on it was written against the old
statement. Which of those arguments are still correct? In a short
paper, the answer comes from rereading and memory. In a long project spread
across many sessions and agents, neither can be relied on. This is the
position $L_s$ put the project of Section~\ref{sec:motivation} in.

\begin{figure}[!htbp]
\centering
\includegraphics[width=\linewidth]{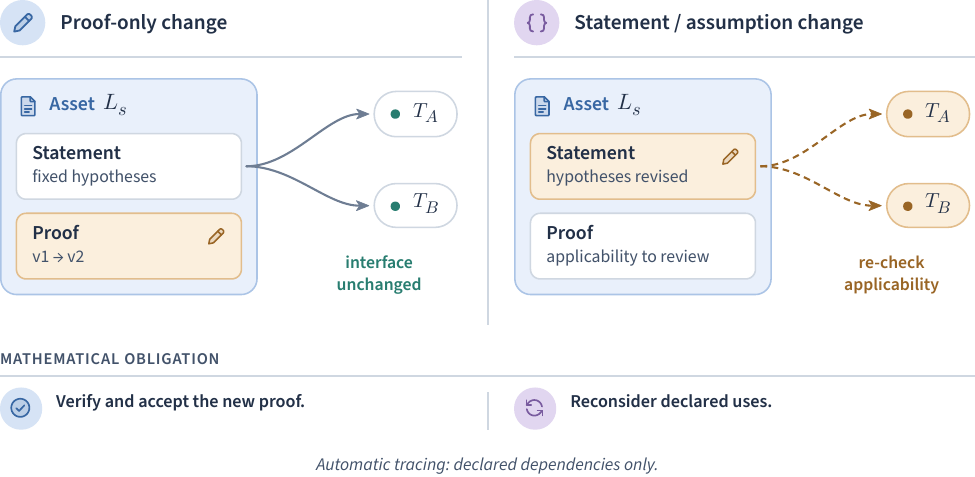}
\caption{Two kinds of revision to $L_s$. Left: a new proof of the same
statement must be checked and accepted again, but results that use
$L_s$ are unaffected. Right: a change to the statement or its
assumptions requires reconsidering every declared use. Arrows show
affected uses, not stored reference directions.}
\label{fig:change-impact}
\end{figure}

Software engineers meet a similar problem whenever they change a
function that other code calls. Their answer is to separate what a
function promises from how it keeps the promise. The promise is the
interface: what the function takes and what it returns. How it keeps
the promise is the implementation. Callers rely only on the interface,
so the implementation can be rewritten freely, whereas a change to the
interface means every caller must be looked at again
\citep{parnas1972,meyer1992contract}. A lemma divides the same way. Its
statement is a promise: under these hypotheses, this conclusion holds.
Its proof is one way of keeping that promise.
Figure~\ref{fig:change-impact} shows what this means for the two ways
$L_s$ might have changed.

\textbf{If only the proof had changed.} Suppose a shorter proof of $L_s$
had turned up, with the statement exactly as before. The promise is the
same, so nothing that relied on it needs a second look. The new proof
itself is another matter. It has not been checked, so the approval of
$L_s$, which was tied to the old content, lapses until the new proof is
verified and accepted. The disruption stays inside $L_s$.

\textbf{When the statement changes.} What actually happened is harder.
Once $L_s$ required a stronger assumption, both routes were relying on
a promise that had been withdrawn. SEEK-MATH takes over the part of the
work that memory does poorly: it follows the declared links back from
$L_s$ and lists every result that uses it, here one in Route~A and one
in Route~B. Depending on the project's policy, approved results among
them return to draft or are flagged for rechecking
(Appendix~\ref{app:policies}), so that no one builds on them by
accident. Looking at Route~A, an agent or the researcher
finds that the stronger assumption already holds there, and nothing
needs to change. In Route~B it does not, and the missing step becomes a
new claim $N$. One revision thus ends with one use confirmed and one
new open problem, and the record shows how each came about.

This help has a clear boundary. SEEK-MATH sees only the links that were
recorded. If an argument used $L_s$ without saying so, the change will
pass it by. A maintenance step scans the text of the record for
mentions that may be missing links, but it is a heuristic, not a
guarantee. Table~\ref{tab:contracts} collects how the record responds
to this and the other events met so far, and which part of each
response is done by software and which is left to agents and
researchers.

\begin{table}[!htbp]
\centering\small
\caption{How the record responds to each kind of event. Responses are
marked as \emph{enforced} (performed or blocked by software),
\emph{recorded} or \emph{traced} (stored or located by software), or
\emph{delegated} (left to an agent or researcher).}
\label{tab:contracts}
\begin{tabularx}{\linewidth}{@{}>{\raggedright\arraybackslash}p{0.22\linewidth}>{\raggedright\arraybackslash}X>{\raggedright\arraybackslash}p{0.27\linewidth}@{}}
\toprule
Event & Response & Limit \\
\midrule
A Plan fails & Obstruction kept, target stays open (recorded) & Failure is not refutation \\
Proof replaced, statement unchanged & Approval of that result withdrawn (enforced); new proof checked (delegated) & Uses of the statement are unaffected \\
Accepted statement or Declaration changes & Declared uses located and reverted or flagged by policy (traced); each use reconsidered (delegated) & Only declared links are traced \\
Verifier confirms a version & Verdict stored with the inputs examined (recorded) & Informal checking can still miss errors \\
A version is accepted & Approval bound to that content (enforced) & Acceptance does not guarantee truth \\
\bottomrule
\end{tabularx}
\end{table}

So far the project has seen a failed attempt and a revised statement. There still remains another kind of event: a claim shown to be false by a
counterexample. This case matters because it is easy to confuse with a
failed attempt, yet SEEK-MATH treats the two oppositely. A failed
attempt leaves its claim open while an accepted counterexample retires it.
The next example shows this on a short piece of real mathematics.

\subsection{A Worked Example}
\label{sec:walkthrough}

Consider a claim that many students believe at first: a pointwise limit
of continuous functions on $[0,1]$ is continuous. Call the claim $Q$, and
suppose an agent is asked to prove it. Before any proof work starts, a
counterexample search turns up the sequence $f_n(x)=x^n$. Each $f_n$ is
continuous, but the limit is $0$ for $x<1$ and $1$ at $x=1$. The
sequence is recorded as an Asset $X$ with a \code{refutes} link to $Q$.
Compare this with $L_a$. Had the agent simply tried to prove $Q$ and
failed, $Q$ would have stayed open, because a failed proof does not show
that no proof exists. $X$ does show this, and once it is checked and
accepted, $Q$ is deprecated.

Neither $Q$ nor $X$ is deleted. Keeping them stops a later session from
trying to prove $Q$ again, and it tells any reader why the corrected
theorem carries the hypothesis it does. What to do next, however, is a
research decision. The counterexample shows where things go wrong, since
the convergence is not uniform near $1$, but it does not say how to
repair the claim. Here the natural repair is to strengthen the
hypothesis, which gives the theorem $T$: a uniform limit of continuous
functions is continuous \citep{lebl2026analysis}. Refutations often
reshape theorems in this way \citep{lakatos1976proofs}, and the record
keeps the whole sequence. $T$ is a new Asset that uses a Declaration $D$
for uniform convergence. An Idea suggests approximating the limit
everywhere by a single $f_N$, and a Plan inspired by that Idea produces the standard
$\varepsilon/3$ proof \citep{lebl2026analysis}.

\begin{figure}[!htbp]
\centering
\includegraphics[width=\linewidth]{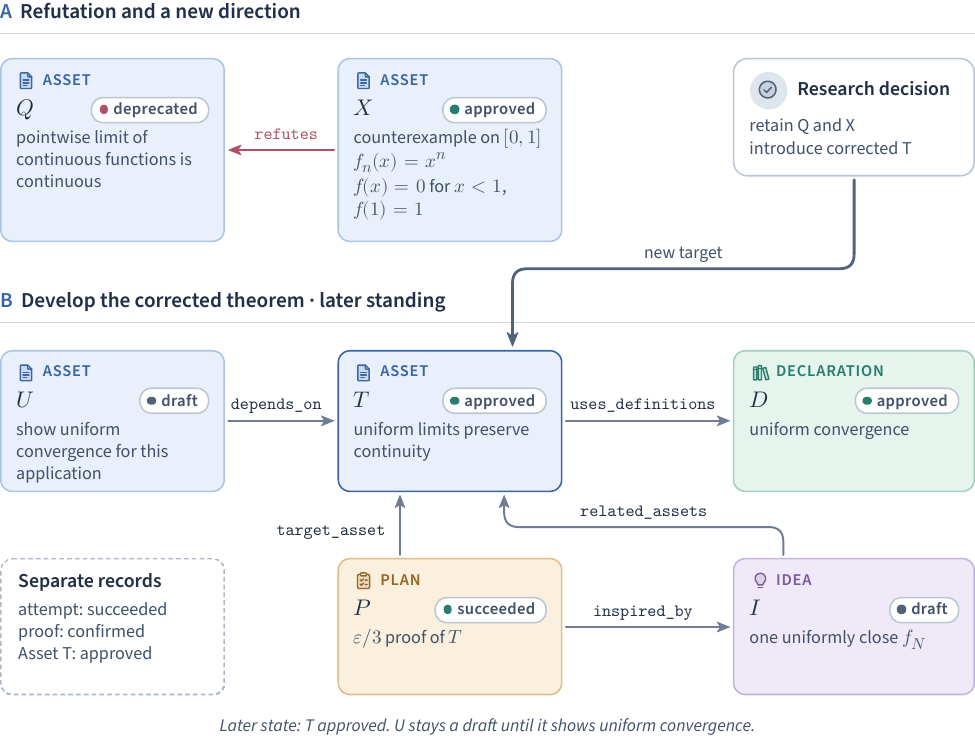}
\caption{The convergence example. (A) The accepted counterexample $X$
refutes $Q$; introducing the corrected theorem $T$ is a separate
research decision. (B) A later state in which $T$ is approved, recorded
separately from the success of its Plan and the confirmation of its
proof. The application $U$ stays a draft until it shows uniform
convergence in its own setting. Arrows labeled with relation names
follow stored directions; the unlabeled arrow is a workflow step.}
\label{fig:example-ontology}
\end{figure}

Figure~\ref{fig:example-ontology} shows the result. Panel~(B) is a later
state in which $T$ is approved, and it takes three separate records to
get there: the Plan succeeded, so a proof exists; a verifier confirmed
it, so someone other than its author has checked it; and the project
accepted $T$, so later work may rely on it. Each of these can happen
without the next. The panel also shows an application $U$ that cites
$T$, for instance to show that a function defined by a series is
continuous. $U$ relies on the statement of $T$, its interface, and that
statement asks for uniform convergence. Approving $T$ does not show that
the sequence in $U$ converges uniformly, so $U$ stays a draft until it
proves this. It is the same lesson as Route~B in
Section~\ref{sec:integration}: a theorem's hypotheses must be met
wherever it is used.

Between them, the two examples have now produced every kind of record
this section introduced: claims and their links, a failed attempt, a
revised statement, a refutation, and a result approved for use. What
the records do not show is the work that produced them. Someone decided
to search for a counterexample before proving $Q$, someone checked the
proof of $T$, and someone chose to approve it. Who does each of these,
in what order, and under which rules is the question of requirements
R4--R6, taken up in Section~\ref{sec:implementation}.

\section{Research Orchestration}
\label{sec:implementation}

Section~\ref{sec:principles} described what the record of a project
contains at a given moment. This section describes how the record changes
as work is done on it: who does the work, in what order, and under which
checks. We return to the project of Section~\ref{sec:motivation} on the
morning after the session ended. $L_s$ has been accepted in its stronger
form, $L_a$ is open with one recorded obstruction, and $N$ and $T$ are
unresolved. Three questions arise at once: what should be worked on next,
who does the mathematics, and who decides what the project accepts.
SEEK-MATH gives these three jobs to three different parties. A software
\emph{controller} chooses each step and checks what comes back; AI
\emph{agents} do the mathematical work within a step; and the
\emph{researcher} sets the goals and has the final say on acceptance. The
rest of this section follows one day of work on the project and shows how
requirements R4--R6 shape the interaction.

\subsection{Steps and Roles}
\label{sec:pipeline}
\label{sec:cycle}

The controller begins by looking for work that can proceed. $T$ cannot:
Route~A still needs $L_a$, and Route~B still needs $N$. Both $L_a$ and $N$,
however, are ready, so the day starts with them.

Work in SEEK-MATH is done in \emph{steps}, and each step does one kind of
work on one target (R4). There are four kinds of work, or \emph{stages}:
counterexample search, planning, execution of a selected Plan, and
verification. Table~\ref{tab:role-contracts} lists the roles these stages call for,
together with an additional role, explaining accepted proofs to the
researcher. The roles are types of work, not separate systems; any of them can be
given to a prompted session of Claude Code, Codex, or Antigravity. Each
role also has a limit, and the limits are what keep the steps honest. A
prover works on a fixed target and may not change or accept it, and a
verifier gives a verdict but does not approve.

\begin{table}[!htbp]
\centering\small
\caption{Agent roles and their limits.}
\label{tab:role-contracts}
\begin{tabularx}{\linewidth}{@{}>{\raggedright\arraybackslash}p{0.16\linewidth}>{\raggedright\arraybackslash}X>{\raggedright\arraybackslash}X@{}}
\toprule
Role & Contribution & Limit \\
\midrule
Searcher & Candidates or counterexamples & A finite search does not establish completeness \\
Prover & Argument or obstruction for a fixed target & Does not alter or accept the target \\
Verifier & Verdict and reasons for one version & A verdict is not an approval \\
Teacher & Explanation or proposed rewording of a proof & Understanding belongs to the researcher, and any rewording is checked again \\
\bottomrule
\end{tabularx}
\end{table}

\begin{figure}[!htbp]
\centering
\includegraphics[width=\linewidth]{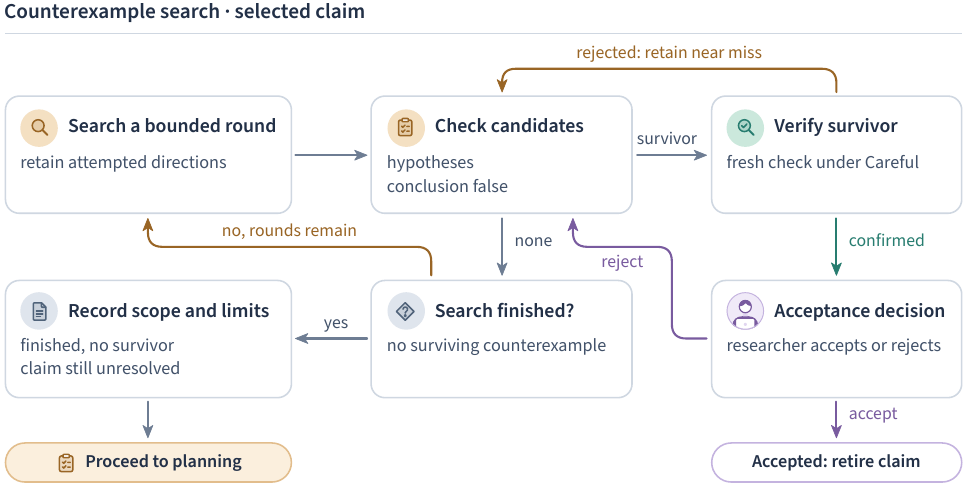}
\caption{Counterexample search under the default policy. The search runs
for a bounded number of rounds. If no candidate survives, the claim stays
unresolved and proof work begins; a surviving candidate is verified and
then accepted or rejected.}
\label{fig:counterexample-loop}
\end{figure}

Since $N$ is a new claim, the first step on it is a counterexample search.
An agent proposes a few candidates and tests each against the hypotheses
of $N$ and the negation of its conclusion. None survives. The search
records which directions it tried and how far it went, and $N$ remains
unresolved: an empty search is no evidence that a claim is true
(Figure~\ref{fig:counterexample-loop}). Had a candidate survived, it would
have been verified before it could refute anything.

Each step runs in a fresh agent session. The controller hands the agent a
short task description, naming the target, the inputs, the expected output,
and the files the agent may change, and the agent returns a structured
report. Nothing passes from one step to the next except what has been
written into the record. Instead of the whole project, the agent receives a
\emph{context pack} built for its target. The next step on $L_a$ shows why
this matters. Its pack contains the statement of $L_a$, the Declarations it
uses, the statements of its prerequisites, and the obstruction left by
yesterday's failed Plan, so the new attempt starts from where the last one
broke rather than from scratch. Prerequisites appear as statements only,
for the reason given in Section~\ref{sec:integration}: an argument that uses
a lemma should depend on what the lemma says, not on how it was proved. The
pack also lists what it left out, and the agent can ask for any of it. The
pack is only as complete as the record, however; a relevant result that was
never linked to $L_a$ will not appear in it.

\begin{figure}[!htbp]
\centering
\includegraphics[width=\linewidth]{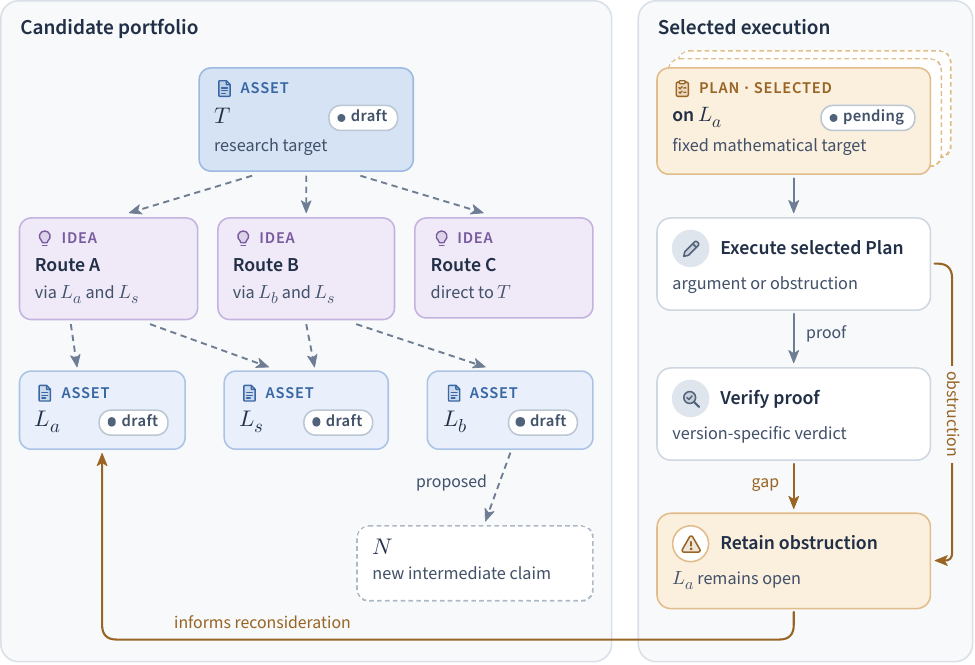}
\caption{A larger research portfolio. Routes A and B share the lemma
$L_s$, Route C attacks $T$ directly, and a new intermediate claim $N$
emerges during work on $L_b$. Dashed links mark proposed routes or
prerequisites. Planning may run in parallel, but one selected Plan with a
fixed target executes at a time. An obstruction or a rejected proof leaves
$L_a$ open and feeds back into planning.}
\label{fig:theorem-workflow}
\end{figure}

Small, self-contained steps have three further benefits, all of which the
day relies on. Steps can run in parallel where this is safe: while the new
attempt on $L_a$ proceeds, two planning agents propose different
reductions for $N$, each recorded as an Idea, and one is selected while the
other stays available. Execution, by contrast, runs on one selected Plan at
a time, with a fixed target and a checklist. Steps can also go to different
models, so the proof of $N$ written by one model can be checked by another.
And a result can be checked by an agent that has not seen how it was
produced, which is the basis of Section~\ref{sec:verification}.
Figure~\ref{fig:theorem-workflow} shows the same pattern on a larger
portfolio, with a third route and a further lemma $L_b$.

\subsection{Choosing the Next Step}
\label{sec:theorem-workflow}
\label{sec:challenge-plan-execute}

Every choice so far, from starting with $L_a$ and $N$ to searching $N$ for
counterexamples before planning, was made by the controller, and none of
them required mathematical judgment. The controller works from the state
of the record and the project's policy by fixed rules (R5). It reads the
required results and their declared prerequisites and selects targets whose
prerequisites are ready. Missing objects, incomplete statements, and
dependency cycles must be resolved before work continues on the results
they affect, and the researcher can steer the order by marking a focus. The
controller chooses \emph{what} to work on, never \emph{how}: whether to
adapt an argument from a related setting, construct an example, or look
for another reduction is left to the agent within the step.

\begin{figure}[!htbp]
\centering
\includegraphics[width=\linewidth]{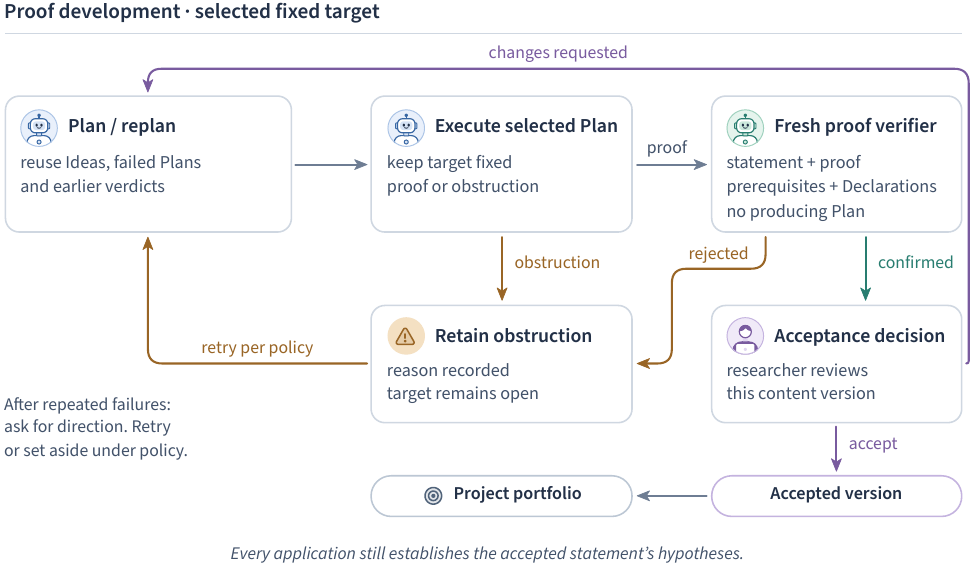}
\caption{Proof development under the default policy. A Plan on a fixed
target produces a proof or an obstruction. A proof is checked by a fresh
verifier and then accepted or returned for changes; an obstruction is
recorded and informs the next Plan. After repeated failures, the
controller asks the researcher for direction; in an autonomous run, the
agent itself gives the target more attempts or sets it aside.}
\label{fig:theorem-recovery}
\end{figure}

When a step returns, its outcome decides the next one
(Figure~\ref{fig:theorem-recovery}). The proof of $N$ goes to
verification. The new attempt on $L_a$ fails again, at a different point,
and leaves a second obstruction in the record; the controller schedules
another Plan informed by both. If $L_a$ keeps failing, the rules stop the
loop. After a set number of failed Plans or rejected proofs since the last change of
direction, the controller asks the researcher how to proceed, and if no
answer comes, the policy allows one more attempt or sets $L_a$ aside. The
project as a whole also has an effort budget. When no eligible work remains
or the budget runs out, open questions stay open; the project is never
marked complete while its goals are unproved. Appendix~\ref{app:policies}
gives the default rules.

Fixed rules do not mean a fixed plan. Under more autonomous settings,
agents can change course on their own. With $L_a$ resisting and $N$ within
reach, an agent may propose setting Route~A aside and pursuing $T$ through
Route~B alone. It may also carry an idea from one route to another, or
propose a weaker statement or a new intermediate goal. Such proposals are
recorded, and the original goal is never silently replaced. The researcher,
or a rule the researcher has enabled, can also extend the required results
on top of what is already accepted. Both case studies in
Section~\ref{sec:research-outcomes} depend on this: Case~1 extends its goal
four times, and in Case~2 the agent abandons a stalled route and later
carries results back to it.

\subsection{Checking and Acceptance}
\label{sec:verification}
\label{sec:researcher}
\label{sec:review}
\label{sec:presets}
\label{sec:version-review}

The proof of $N$ now goes to a verifier. Under the default policy, a fresh
session receives the statement of $N$, the proof, the Declarations it uses,
and the statements of its prerequisites, but not the Plan that produced
the proof. Withholding the Plan keeps the verifier from following the
producer's reasoning instead of checking it, since language models are
poor at catching their own errors without outside feedback
\citep{huang2024selfcorrect}. The verifier is instructed to reject any step
that rests on an unproved observation or on a claim outside its pack. Its
verdict and reasons are stored against the exact proof version it
examined. Had it found a gap, the gap would have become an obstruction for
the next attempt, just like the failures on $L_a$.

The verifier confirms the proof, but that does not yet make $N$ available
to Route~B. Only an approval does, and approval comes either from the
researcher or from a rule the researcher has enabled. A rule may approve an
ordinary proof only when the evidence matches the exact proof and
statement, the statements it relied on are unchanged, and its prerequisites
are themselves approved. Approval records are written by SEEK-MATH after
these conditions are checked; agents cannot create or edit them through the
supported tools.

How much checking happens before approval is a matter of policy. The
default preset, Careful, runs an independent verifier on every proof, as
here; Fast skips that step, and a researcher can also reserve proof
checking for themselves. The presets also differ in how they handle later
revisions (Section~\ref{sec:integration}), and Appendix~\ref{app:policies}
lists their defaults. An approved result therefore means accepted under the
policy in force at the time, not one fixed level of review. Under any
policy, informal checking can miss errors, and approval is a decision to
rely on a result, not a proof that it is true.

\subsection{Continuing Across Sessions and People}
\label{sec:knowledge}
\label{sec:bounded-autonomy}
\label{sec:roles}
\label{sec:autonomy}
\label{sec:teaching}
\label{sec:interaction}
\label{sec:sharing}

By the end of the day, the record looks different. $N$ is approved, so
Route~B has everything it needs and $T$ can be attempted along it. $L_a$ is
still open, now with two obstructions. When the session ends, SEEK-MATH
writes a handoff that records where work stopped and what is pending, such
as a request for the researcher's direction on Route~A. Because every step
reads from and writes to the record, the project does not depend on this
session (R6). Tomorrow's session, possibly with a different model, starts
from the stored objects, approvals, and obstructions, without reading
today's conversation.

The same holds across people. Several researchers can share one project,
each running a local controller and agent on a common record. Changes are
exchanged only with the researcher's confirmation, and conflicting edits
are kept for resolution rather than overwritten
(Appendix~\ref{app:sharing}). In Case~2, two collaborators alternated on
one project for 32 days in this way, without handing work over in person.

Throughout, the researcher holds the authority the controller and agents
lack: the project's goals, its checking policy, who may approve what, and
how far agents may act on their own. The researcher also decides what to
understand. Having access to an accepted proof is not the same as
understanding it \citep{thurston1994proof,naur1985theory}, so a teaching
chat lets the researcher study accepted proofs and keep private notes of
what they have studied, without changing any result's standing.

\subsection{Implementation}
\label{sec:architecture}
\label{sec:bindings}

\begin{figure}[!htbp]
\centering
\includegraphics[width=\linewidth]{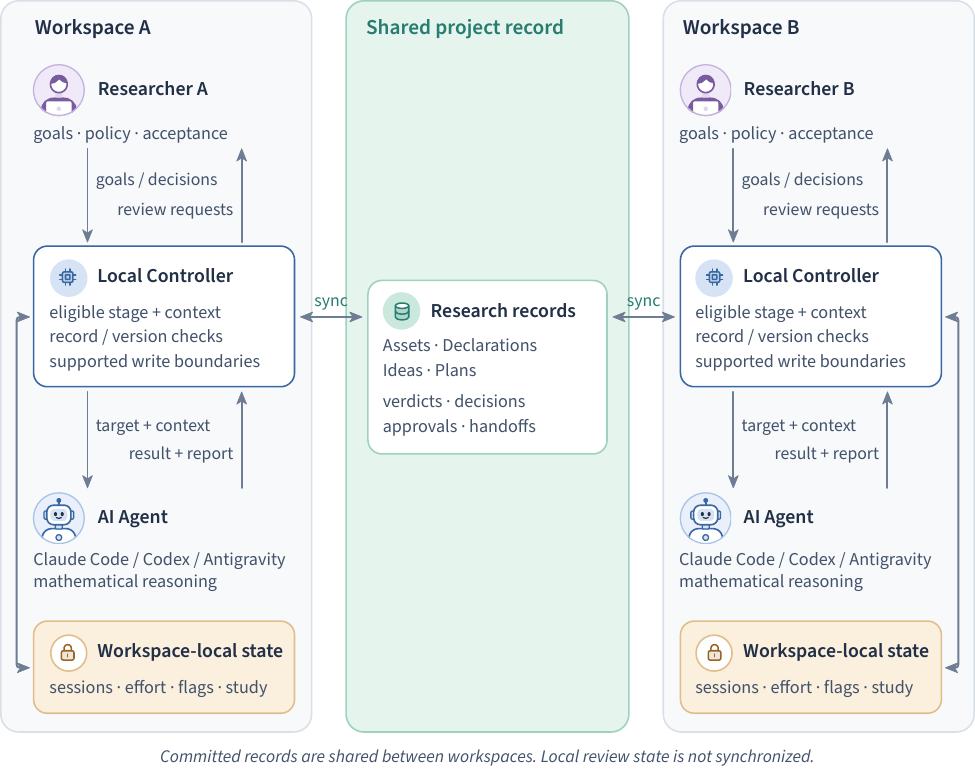}
\caption{Implementation layout. Researchers set goals, policies, and
acceptance decisions; agents do the mathematical work; a local controller
selects steps, assembles context, and checks records and versions. Shared
research records are synchronized between collaborators, while session
state, effort counters, recheck flags, and study marks stay local to each
workspace.}
\label{fig:architecture}
\end{figure}

SEEK-MATH is open-source software with two front ends, a VS Code extension
and an Antigravity App plugin, and works with Claude Code, Codex, and
Antigravity as agents. Figure~\ref{fig:architecture} shows the layout.
Research records are plain-text files kept in the project repository, so
any session that can read the files can resume the project. The controller
guides each agent through a stage-specific skill file and checks the
returned report before moving on. Runtime hooks restrict which files an
agent can change, and a Model Context Protocol (MCP) bridge carries the
agent's questions and approval requests to the researcher. The
orchestration rules live in a domain-neutral kernel, separate from the
mathematical definitions and from the host editor, so the same rules can
drive other reasoning models and, in principle, other research domains.
Section~\ref{sec:research-outcomes} reports what happened when these rules
ran on two real projects.

\section{Case Studies}
\label{sec:research-outcomes}

To evaluate SEEK-MATH on real research-level mathematics, we report two research cases. Case~1 tests human-in-the-loop goal extension and statement repair in a problem of geometric analysis. It is compared against a from-start Codex replay as a baseline. Case~2 tests a long-term autonomous run by two collaborators that produced a new $\alpha$-Einstein existence theorem.
\subsection{Case 1: Human-in-the-Loop Guided Investigation}
\label{sec:case1}

Case~1 examines how SEEK-MATH supports an open-ended mathematical exploration project under close human guidance.

\paragraph{Mathematical problem and setting.}
This is a problem in geometric analysis about collapsing theory of locally conformally flat (LCF) manifolds. Bounded-curvature collapsing theory has been studied extensively, and classical results describe non-collapsing LCF manifolds with constant scalar curvature~$1$, but their collapsing degeneration had not been systematically characterized, leaving open questions about the moduli space of such metrics. The project began with an open-ended question rather than a predetermined theorem or conjecture statement:

\begin{problem}
Let $\{(M_i^n,g_i)\}$ be a sequence of compact locally conformally flat manifolds of constant scalar curvature $1$ with uniformly bounded curvature and diameter. What can be said about these sequences and their collapsing Gromov--Hausdorff limit?
\end{problem}

A single researcher ran SEEK-MATH with \code{gpt-6.1-sol}, allowing up to 3 proof attempts per research Asset, and chose the involvement setting that reviews everything, so that mathematical direction remained closely human-in-the-loop.

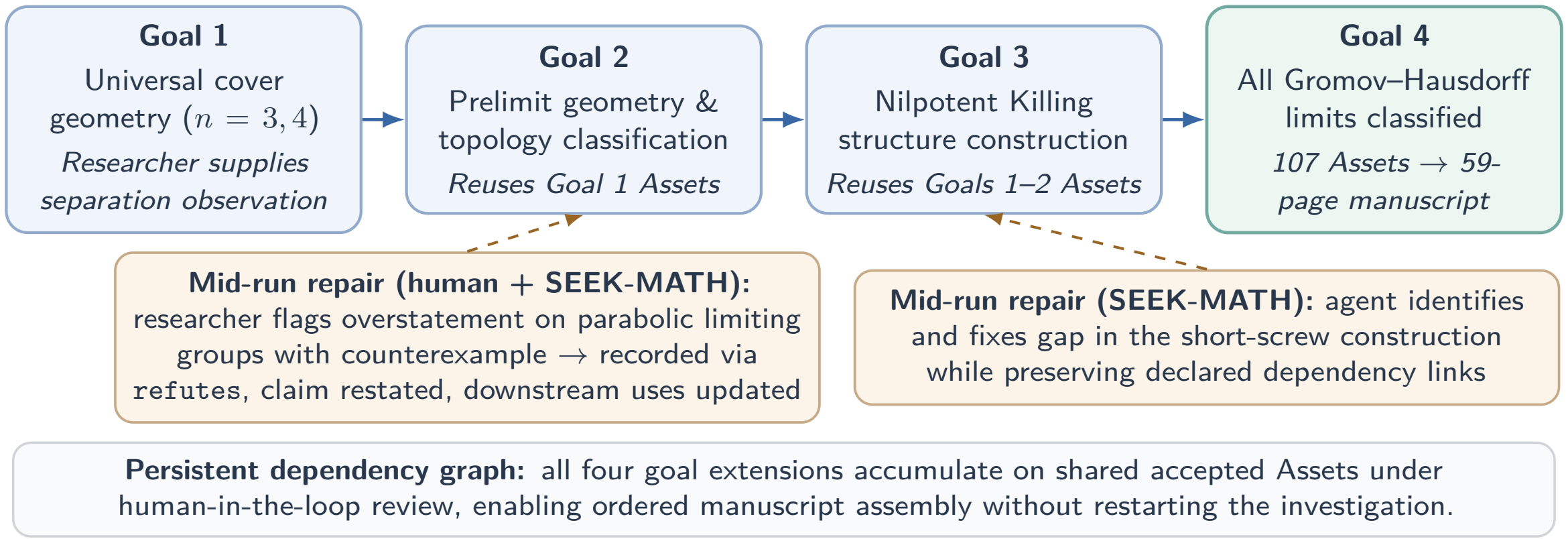
\begin{figure}[!htbp]
\centering
\begin{tikzpicture}[
  x=1cm, y=1cm,
  stage/.style={
    draw=meBlue!55, fill=meSky, line width=0.8pt, rounded corners=6pt,
    text width=3.15cm, minimum height=1.85cm, align=center, inner sep=5pt,
    text=meInk, font=\sffamily\fontsize{8.5}{10.5}\selectfont
  },
  stagefinal/.style={
    draw=meGreen!65, fill=meMint, line width=0.9pt, rounded corners=6pt,
    text width=3.15cm, minimum height=1.85cm, align=center, inner sep=5pt,
    text=meInk, font=\sffamily\fontsize{8.5}{10.5}\selectfont
  },
  arr/.style={-{Latex[length=2.2mm]}, draw=meBlue, line width=0.9pt},
  note/.style={
    draw=meAmber!55, fill=mePeach, line width=0.7pt, rounded corners=5pt,
    align=center, inner sep=5pt, text=meInk,
    font=\sffamily\fontsize{8.2}{10}\selectfont
  },
  bar/.style={
    draw=meInk!22, fill=meBackground, line width=0.65pt, rounded corners=5pt,
    align=center, inner sep=4.5pt, text=meInk,
    font=\sffamily\fontsize{8.2}{10}\selectfont
  }
]
  \node[stage] (s1) at (0,0)
    {\textbf{Goal 1}\\[2pt]Universal cover geometry ($n=3,4$)\\[2pt]\textit{\scriptsize Researcher supplies separation observation}};
  \node[stage] (s2) at (3.95,0)
    {\textbf{Goal 2}\\[2pt]Prelimit geometry \& topology classification\\[2pt]\textit{\scriptsize Reuses Goal 1 Assets}};
  \node[stage] (s3) at (7.90,0)
    {\textbf{Goal 3}\\[2pt]Nilpotent Killing structure construction\\[2pt]\textit{\scriptsize Reuses Goals 1--2 Assets}};
  \node[stagefinal] (s4) at (11.85,0)
    {\textbf{Goal 4}\\[2pt]All Gromov--Hausdorff limits classified\\[2pt]\textit{\scriptsize 107 Assets $\rightarrow$ 59-page manuscript}};

  \draw[arr] (s1.east) -- (s2.west);
  \draw[arr] (s2.east) -- (s3.west);
  \draw[arr] (s3.east) -- (s4.west);

  \node[note, text width=6.6cm] (r1) at (2.8,-2.15)
    {\textbf{Mid-run repair (human + SEEK-MATH):} researcher flags overstatement on parabolic limiting groups with counterexample $\rightarrow$ recorded via \code{refutes}, claim restated, downstream uses updated};
  \node[note, text width=6.6cm] (r2) at (10.1,-2.15)
    {\textbf{Mid-run repair (SEEK-MATH):} agent identifies and fixes gap in the short-screw construction while preserving declared dependency links};

  \draw[-{Latex[length=1.8mm]}, draw=meAmber, line width=0.75pt, dashed] (r1.north) -- (s2.south);
  \draw[-{Latex[length=1.8mm]}, draw=meAmber, line width=0.75pt, dashed] (r2.north) -- (s3.south);

  \node[bar, text width=14.9cm] (bg) at (5.925,-3.65)
    {\textbf{Persistent dependency graph:} all four goal extensions accumulate on shared accepted Assets under human-in-the-loop review, enabling ordered manuscript assembly without restarting the investigation.};
\end{tikzpicture}
\caption{Progressive goal extension in Case~1. Starting from an open-ended question on collapsing locally conformally flat manifolds, the researcher extended the project goal four times on top of shared accepted Assets while both human and agent identified and repaired mid-run defects.}
\label{fig:case1-progression}
\end{figure}

\paragraph{Progressive goal extension and mid-run repair.}
Rather than restarting as the mathematical picture clarified, the researcher extended the project goal four times, building each new target on top of previously accepted Assets (Figure~\ref{fig:case1-progression}). First, the project aimed at the universal covering geometry in dimensions $n=3$ and $n=4$. The researcher gave the key geometric observation behind the local-to-global separation lemma, and the agent working in SEEK-MATH completed the covering classification under that guidance. The researcher then extended the goal to classify prelimit geometry and topology, construct the nilpotent Killing structure, and classify all possible Gromov--Hausdorff limits, sequentially. Across these four extensions, SEEK-MATH accumulated 107 research Assets in one dependency graph so earlier results remained directly reusable.

Both the researcher and the agent caught mathematical errors during the run, and each repair exercised the version-specific revision rules of Section~\ref{sec:integration}. In one instance, the researcher found an overstated claim about parabolic-type limiting groups and supplied a counterexample. SEEK-MATH recorded the refutation, restated the theorem, and then updated affected downstream work. In another instance, the agent detected and repaired a gap in the short-screw construction.

\paragraph{Outcome and verification.}
Working in SEEK-MATH, the researcher and agent established the required local Assets, maintained their dependency graph, and assembled the results in logical order into a 59-page manuscript \cite{wang2026lcf}. Every theorem was individually checked by verifier agents in SEEK-MATH and verified by the researcher. The main result is summarized below:

\begin{theorem}
Let $\{(M_i^n,g_i)\}$ be a sequence of compact locally conformally flat manifolds of constant scalar curvature $1$ with uniformly bounded curvature and diameter, in dimension $n=3$ or $4$. Then the universal cover is non-collapsing, with two possible covering geometries: $\mathbb{S}^n$ and $\mathbb{R}\times\mathbb{S}^{n-1}$. For all sufficiently large $i$, $(M_i^n,g_i)$ is classified, a nilpotent Killing structure is constructed, and all possible Gromov--Hausdorff limits are classified.
\end{theorem}

\paragraph{Retrospective ordinary-Codex replay.}
To examine how a general-purpose coding agent behaves on the same trajectory without SEEK-MATH's harness, we ran a from-start retrospective replay using ordinary Codex. The baseline received 21 user messages from the original session, revealed one at a time after each response, with workspace file tools and hosted web search enabled under \code{gpt-6.1-sol} at high reasoning effort. It received no prior assistant replies and no SEEK-MATH artifacts, and a fresh session of the same model reviewed the resulting manuscript. Table~\ref{tab:case1-replay-setup} lists the setup, and Table~\ref{tab:case1-replay-eval} reports the provisional component assessment.

\begin{table}[!htbp]
\centering\small
\caption{Case~1 retrospective replay setup using ordinary Codex without the SEEK-MATH harness.}
\label{tab:case1-replay-setup}
\begin{tabularx}{\linewidth}{@{}>{\raggedright\arraybackslash}p{0.26\linewidth}>{\raggedright\arraybackslash}X@{}}
\toprule
Replay parameter & Observation \\
\midrule
Inputs & 21 original user messages, revealed sequentially \\
Excluded materials & Previous assistant answers and all SEEK-MATH research artifacts \\
Baseline environment & Ordinary Codex with workspace file operations and hosted web search \\
Model & \code{gpt-6.1-sol}, high reasoning effort \\
Outputs & Responses to all 21 inputs; LaTeX manuscript and PDF \\
Active runtime & 69.8 minutes \\
Review & Fresh session of the same model \\
\bottomrule
\end{tabularx}
\end{table}

\begin{table}[!htbp]
\centering\small
\caption{Provisional assessment of mathematical components produced by the ordinary-Codex replay.}
\label{tab:case1-replay-eval}
\begin{tabularx}{\linewidth}{@{}>{\raggedright\arraybackslash}p{0.28\linewidth}>{\raggedright\arraybackslash}p{0.23\linewidth}>{\raggedright\arraybackslash}X@{}}
\toprule
Research component & Provisional assessment & Main unresolved issue \\
\midrule
Local conformal estimates & Supported & Requires stated geometric hypotheses \\
Covering and noncollapse arguments & Supported under stated hypotheses & Does not establish the full global convergence framework \\
Group-theoretic restrictions & Supported & Holonomy restrictions do not determine global topology \\
Low-dimensional classification & Conditional & Compatibility of developing maps and equivariant convergence \\
Compact-component exclusion & Conditional & Uniform control of approximating finite-group orbits \\
Singularity asymptotics & Conditional & Additional smooth-extension and normalization assumptions \\
\bottomrule
\end{tabularx}
\end{table}

Ordinary Codex produced useful local arguments, checked examples, and noted limits on its own. Its main bottleneck was closing the global argument: several downstream classification claims stayed conditional on an unproved global convergence framework and extra assumptions. 

To keep the comparison objective, we ran the replay before the paper became public. The replay only reflects the quality of the output theorems under the same trajectory of prompts. A limitation is that no suitable benchmark exists for long-term scientific exploration. The variability of LLM answers is another source of error. A possible direction is to build a hidden set of human-in-the-loop mathematical discovery trajectories that remain unpublished to test these agents on long-term work, but this is beyond the scope of this paper.

Case~1 shows SEEK-MATH supporting an evolving goal across four extensions, accumulating and reusing 107 Assets, integrating human and agent repairs, and assembling a 59-page manuscript, within the scope of one researcher and one domain.

\subsection{Case 2: Long-Term Autonomous Investigation}
\label{sec:case2}

Case~2 tests SEEK-MATH in a month-long, autonomous run carried out by two collaborators on a new geometric flow theory. The problem
was posed by the fourth author and collaborators (referred to below as
the math research group), and only limited prior results are public
\cite{guo2026long}; the basic analytic theory had been proved internally and was supplied as starting context. The math research group expected a long-term project involving hundreds of necessary Assets and proofs, about half of them routine and half likely to need new ideas. This makes it a demanding test of SEEK-MATH for two reasons. First, SEEK-MATH has to keep proving new Assets on top of a large number of existing ones and keep generating new ideas while keeping the context manageable. Second, the group believed the problem to be fully provable, with no step beyond the capability of current foundation models. Running autonomously, SEEK-MATH must find its own way to solve the problem and organize everything with limited human guidance.

\paragraph{Mathematical problem and setting.}
The project studies a new geometric flow equation, the \emph{$\alpha$-Ricci flow}, studied by the math research group and analogous to the Ricci flow. Building on the internal results and classical Ricci flow with surgery, the math research group set out to prove an existence theorem for $\alpha$-Einstein metrics:

\begin{problem}
Let $M = \mathbb{H}^3/\Gamma$ be a compact hyperbolic 3-manifold, where $\Gamma\subset \operatorname{Isom}(\mathbb{H}^3)$ is a cocompact subgroup. For every cohomology class $[\alpha]\in H^1(M)$, do there exist a metric $g_\alpha$ and a representative $\alpha$ of $[\alpha]$ such that
\begin{equation*}
\left\{\begin{aligned}
&\operatorname{Ric}-\tfrac{1}{4}\alpha\otimes\alpha=-g_\alpha,\\
&d^*_{g_\alpha}\alpha=0?
\end{aligned}
\right.
\end{equation*}
\end{problem}

The target conjecture was a clearly defined goal, but proving it required organizing and checking hundreds of interdependent lemmas and constructions. Two collaborators worked on the same repository under the autonomous involvement setting, with human intervention only when the loop stopped unexpectedly. Sessions used \code{Claude Opus 5.4/5.5} and \code{gpt-6.1-sol}, with up to 3 attempts per Asset.

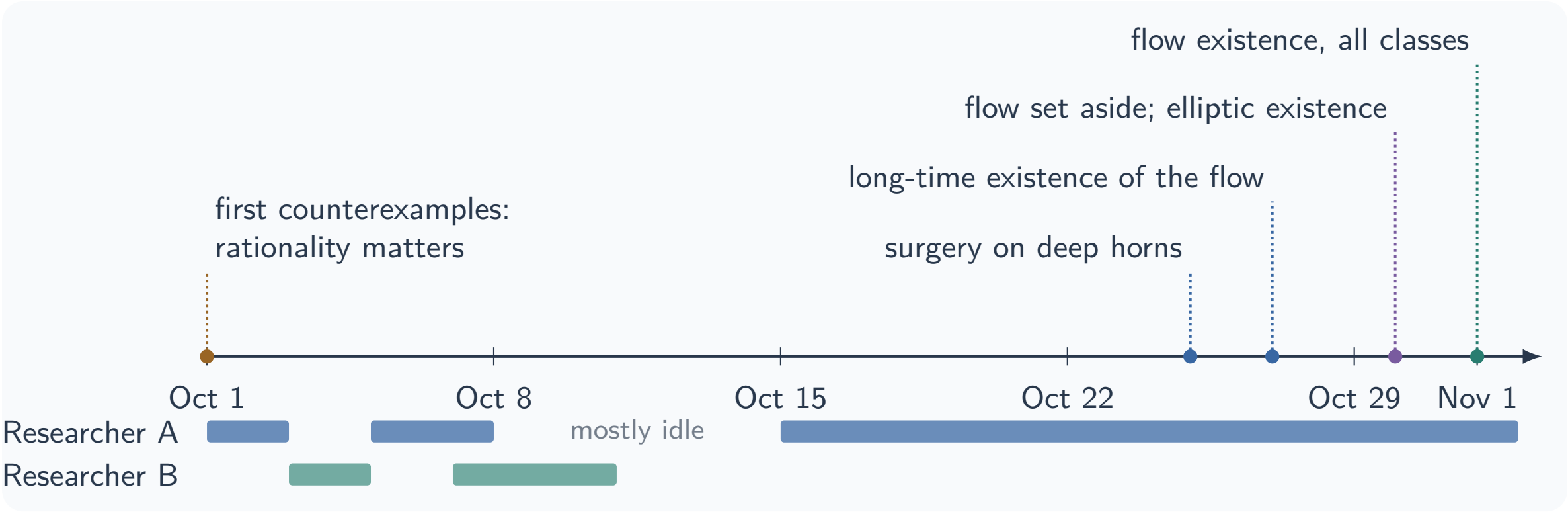
\begin{figure}[!htbp]
\centering
\begin{tikzpicture}[x=0.41cm,y=1cm,font=\sffamily\small]
    \fill[meBackground, rounded corners=6pt] (-5.0,-1.55) rectangle (33.2,3.55);
    \draw[-{Latex[length=2mm]}, draw=meInk, line width=0.8pt] (0,0) -- (32.6,0);
    \foreach \d/\lab in {0/Oct 1, 7/Oct 8, 14/Oct 15, 21/Oct 22, 28/Oct 29, 31/Nov 1}
        {\draw[draw=meInk] (\d,0.09) -- (\d,-0.09) node[below=2pt,font=\sffamily\footnotesize,text=meInk] {\lab};}
    \foreach \d/\lev/\anc/\al/\col/\txt in {
        0/0.85/south west/left/meAmber/{first counterexamples:\\rationality matters},
        24/0.85/south east/right/meBlue/{surgery on deep horns},
        26/1.55/south east/right/meBlue/{long-time existence of the flow},
        29/2.25/south east/right/mePurple/{flow set aside; elliptic existence},
        31/2.95/south east/right/meGreen/{flow existence, all classes}}
        {\draw[densely dotted, draw=\col, line width=0.75pt] (\d,0) -- (\d,\lev);
         \fill[\col] (\d,0) circle (2pt);
         \node[anchor=\anc,align=\al,inner sep=2pt,text=meInk,font=\sffamily\footnotesize] at (\d,\lev) {\txt};}
    \node[anchor=east,font=\sffamily\footnotesize,text=meInk] at (-0.35,-0.75) {Researcher A};
    \node[anchor=east,font=\sffamily\footnotesize,text=meInk] at (-0.35,-1.18) {Researcher B};
    \foreach \a/\b in {0/2, 4/7, 14/32}
        {\fill[meBlue!75, rounded corners=1pt] (\a,-0.86) rectangle (\b,-0.64);}
    \foreach \a/\b in {2/4, 6/10}
        {\fill[meGreen!65, rounded corners=1pt] (\a,-1.29) rectangle (\b,-1.07);}
    \node[font=\sffamily\scriptsize,text=meInk!65] at (10.5,-0.75) {mostly idle};
\end{tikzpicture}
\caption{Case~2 timeline over 32 days. Top: major mathematical milestones dated by acceptance records. Bottom: days on which Researcher~A and Researcher~B ran the loop on the shared Git repository.}
\label{fig:case2-timeline}
\end{figure}

\paragraph{Timeline and scale.}
The project ran for 32 days, from October~1 to November~1, 2026 (Figure~\ref{fig:case2-timeline}), with recorded activity on 26 of those days and a mostly idle interval from October~8 to~14. Table~\ref{tab:case2-stats} summarizes the repository state: 325 research Assets (178 accepted), 31 Declarations, 682 Library results (362 accepted), 252 proof Plans (156 succeeded, 70 failed), 388 Ideas, 467 independent checks, and 253 recorded decisions. The list of required results grew from 8 to 220 over 170 revisions, each new target building on accepted Assets. Both collaborators ran the loop on the same repository, resuming directly from committed project files with no person-to-person handoffs.

\begin{table}[!htbp]
\centering\small
\caption{Case~2: contents of the persistent project record at the end of the 32-day run.}
\label{tab:case2-stats}
\begin{tabularx}{0.82\linewidth}{@{}>{\raggedright\arraybackslash}X>{\raggedleft\arraybackslash}p{0.38\linewidth}@{}}
\toprule
Record category & Count at completion \\
\midrule
Research Assets & 325 (178 accepted) \\
Declarations (definitions) & 31 \\
Library results from the literature & 682 (362 accepted) \\
Proof Plans & 252 (156 succeeded, 70 failed) \\
Ideas & 388 \\
Independent checks & 467 \\
Recorded decisions & 253 \\
Required results of the project & 8 at start, 220 at completion \\
\bottomrule
\end{tabularx}
\end{table}

\paragraph{Key mathematical events and cross-route reuse.}
The work split into two parts: building surgery theory for the $\alpha$-Ricci flow to obtain long-time existence, and proving compactness of the blow-down limit. Four checkpoints show how persistent objects, recorded obstructions, and cross-route Ideas shaped the outcome:

\begin{enumerate}
    \item \emph{Early counterexamples and goal refinement.} On day~1, the agent working in SEEK-MATH recognized that rationality of the cohomology class $[\alpha]$ is essential to the flow-based existence argument. It built a flat circle bundle with an irrational twist violating the stated classification of ends, followed two days later by a rational-twist example. Based on those counterexample Assets, the agent requested narrowing the active flow goal to rational classes.

    \item \emph{Targeted surgery theory.} Developing surgery theory in parallel, the agent compared the setting with classical Ricci flow and concluded that the full canonical neighborhood estimate could not be obtained in the surgery regime. Instead of spending its budget on an overly general estimate, it scoped the target to the estimate actually required (controlling ``deep horns'') and obtained accepted long-time flow existence on October~27.

    \item \emph{Strategic pivot to an elliptic route.} Proving blow-down compactness required excluding hyperbolic-type cusps (handled by minimal-disk techniques as in Ricci flow) and parallel-type cusps, which is a new phenomenon. After repeated failed Plans on parallel-type cusps, and before exhausting its attempt budget, the agent set aside the whole flow argument developed so far (141 accepted Assets, 118 dedicated to the flow) and pursued an \emph{elliptic method}. No project record or prompt mentioned an elliptic approach; the math research group had only discussed it privately in person with no public notes and no leakage to the LLM provider. Working on that route without any flow theory, the agent established existence of $\alpha$-Einstein metrics for every class $[\alpha]$ (removing the rationality restriction) via 13 research Assets resting on 65 Library results, with its five new Assets proved and checked within two hours.

    \item \emph{Cross-route transfer back to the flow proof.} With elliptic existence accepted, the agent returned to the flow proof. Borrowing an Idea from the elliptic argument, it excluded parallel-type cusps with free-boundary minimal disks to finish flow existence for rational classes. Extending to general classes required Diophantine approximation by rational classes, and the exact geometric bound needed (compactness of $\alpha$-Einstein metrics of bounded volume in arbitrary classes) was already stored as an accepted Asset from the elliptic route. The flow proof was completed on November~1, following the elliptic proof on October~30.
\end{enumerate}

\paragraph{Outcome and verification boundary.}
The agent working in SEEK-MATH obtained agent-verified proofs of the existence conjecture via an elliptic route and a flow-with-surgery route that reuses elliptic results, and both proofs are under human audit:

\begin{theorem}[Agent-verified; under human audit]
Let $M = \mathbb{H}^3/\Gamma$ be a compact hyperbolic 3-manifold, where $\Gamma\subset \operatorname{Isom}(\mathbb{H}^3)$ is a cocompact subgroup. Then for every $[\alpha]\in H^1(M)$ there exist a metric $g_\alpha$ and a representative $\alpha$ of $[\alpha]$ such that
\begin{equation*}
\left\{\begin{aligned}
&\operatorname{Ric}-\tfrac{1}{4}\alpha\otimes\alpha=-g_\alpha,\\
&d^*_{g_\alpha}\alpha=0.
\end{aligned}
\right.
\end{equation*}
\end{theorem}

In total, 467 independent verifier checks were recorded across the run, and 178 of the 325 Assets reached accepted status. The math research group are auditing and organizing the full dependency closure and proofs across three drafted manuscripts totaling roughly 400 pages. SEEK-MATH's automated checks provide structured evidence, but they do not replace line-by-line human mathematical refereeing. Single shot prompt to the coding agent cannot finish such long-term job.

Case~2 illustrates three capabilities across a month-long run: autonomous execution over 325 Assets and two alternating researchers without manual handoffs, strategic pivoting when a route stuck despite large sunk work, and cross-route reuse where Ideas and accepted Assets from the elliptic route resolved the remaining obstructions in the flow route. Two methodological limits remain: no retrospective baseline replay was run (the branching trajectory over 32 days makes a controlled variable-matched replay impractical, limiting direct reproducibility), and no standard benchmark currently exists for month-scale theory building.

\section{Related Work}
\label{sec:related}

\subsection{Research Agents for Mathematical Discovery}

Recent systems for automated proving and discovery work in several directions. AlphaProof and Aristotle advance formal theorem proving, while FunSearch and AlphaEvolve discover constructions and algorithms through program-based search \citep{hubert2026alphaproof,achim2025aristotle,tsoukalas2026formal,romeraparedes2024funsearch,novikov2025alphaevolve}. Aletheia, QED, and ProofCouncil develop natural-language proofs through generation, criticism, and verification loops \citep{feng2026,an2026qed,schmitt2026proofcouncil}. Actual mathematical research, however, spans several weeks or even months. A multi-week research investigation needs to track which lemmas remain open, why earlier attempts stuck, and how later edits affect prior work.

Several systems closest to SEEK-MATH also partially address long-horizon coordination. Danus coordinates parallel asset exploration and organizes gathered information through a shared fact graph, with a main agent directing workers and a verifier controlling the admission of new facts \citep{liu2026danus}. Pharos \cite{Dong2026Pharos}, a successor of Danus, plans routes so that free exploration and route collisions are restricted. Danus and Pharos also use a dependency graph of assets and emphasize parallel search over shared facts; one key difference in SEEK-MATH is that the agent is built around the dependency graph. In SEEK-MATH, the dependency graph is the ontology of the agent work: the long-term goal, routes, and status are all recorded in it. All agent orchestration is built around it, so it scales up easily. Routes are structured, so merging and pivoting can be done deterministically. It also keeps failed Plans alongside Ideas, which lets an investigation abandon a stalled route and later carry insights back (Section~\ref{sec:research-outcomes}).

Closest to our work is Euler \citep{chen2026}, which addresses the fragility of unstructured agent logs via an append-only SQLite event store, execution leases, result reconciliation, Git workspace milestones, and a dedicated observability workbench. SEEK shares Euler's commitment to a human-in-the-loop philosophy, but differs in three ways:
\begin{enumerate}
    \item \textbf{Ontology}: Euler centers on workflow contracts and proof, whereas SEEK-MATH introduces the ontology that separates statement interfaces from proof implementations, explicitly distinguishes version-scoped review acceptance from truth, and elevates counterexample testing and failure breakdown records to first-class entities.

    \item \textbf{Agent Design}: Rather than coupling agents to lease-reconciliation schemas inside a standalone console, SEEK offloads task selection and dependency-sliced context assembly to a deterministic kernel—allowing coding agents to focus on reasoning while isolating human comprehension queries in separate teaching chats and supporting incremental repair of pre-existing drafts. Keeping Ideas separate lets vague but important artifacts persist without entering research Assets directly and accumulating uncertainty.
    
\item \textbf{Systems integration}: Instead of maintaining a custom
event database and binary state snapshots that complicate merging
across branches, SEEK stores every object as a plain-text file under
version control, so that research records can be shared, compared, and
merged like code, and Library entries can be reused across projects.

\end{enumerate}

RMA combines specialized reasoning roles, structured memory, literature grounding, and iterative proof refinement \citep{zhao2026rmav2}, while the AI co-mathematician supports open-ended exploration, retrieval, proving, and theory building in a stateful workspace \citep{zheng2026comathematician}. Lightweight workspace systems such as the Agentic Researcher and Iteris sustain cross-session work through persistent instructions, plans, and project files \citep{zimmer2026researcher,chen2026iteris}, and The Station makes reviewed mathematical papers available for subsequent discovery \citep{chung2026discovery}. SEEK-MATH complements these agents by centering continuity on four typed object families and explicit change-impact contracts across sessions and models.

\subsection{Research Engineering for Continuing Mathematical Work}

Knowledge infrastructures such as OMDoc and MathHub formalize mathematical assertions, definitions, proofs, and links independently of single documents \citep{kohlhase2006,iancu2014}. Lean and mathlib support formally checked libraries, and Lean Blueprint ties mathematical exposition to formal declarations and dependency graphs \citep{demoura2015lean,mathlib2020,massot2025blueprint}.

In active informal research, however, many objects are still being developed: proofs may be incomplete, assumptions may change, and later uses may not yet be known. This brings active mathematical research close to software-engineering concerns of explicit interfaces, version histories, and review \citep{parnas1972,meyer1992contract,winters2020swe}. A theorem's statement acts as an interface for later arguments, so replacing a proof and changing a statement call for different review (Section~\ref{sec:interfaces}). Mathematical objects are not executable programs, however, and their correctness cannot generally be established through software tests. Accepting a result for use also remains distinct from understanding its proof \citep{lakatos1976proofs,thurston1994proof}. SEEK-MATH implements these principles over Assets, Declarations, Ideas,
and Plans, connecting exploration, independent verification,
dependency-aware revision, and continuation across sessions and
collaborators. Table~\ref{tab:related-comparison} positions SEEK-MATH against closely related systems along SEEK-MATH's engineering dimensions, based on their published descriptions. Formal proof checking in Lean Blueprint and parallel proof-search scaling in Danus are notable strengths in those systems.

\begin{table}[!htbp]
\centering\scriptsize
\setlength{\tabcolsep}{3pt}
\caption{Positioning of SEEK-MATH relative to closely related systems across ontological, agent-design, and engineering dimensions.}
\label{tab:related-comparison}
\begin{tabularx}{\linewidth}{@{}>{\raggedright\arraybackslash}p{0.14\linewidth}*{6}{>{\raggedright\arraybackslash}X}@{}}
\toprule
System & First-class objects & Dep.\ graph \& invalidation & Failures \& testing & Versioned review & Proof vs.\ stmt. & Scale-up \\
\midrule
Lean Blueprint \citep{massot2025blueprint} & Formal decls. & Decl.\ DAG; full rebuild & No & Kernel type-check & Type vs.\ term & No \\
Danus \citep{liu2026danus} & Verified facts & Fact DAG; manual & Search-level notes & Verifier admission & Not decoupled & No \\
Pharos \citep{Dong2026Pharos} & Facts \& route board & Fact DAG; cascade archive & Text logs \& route board & Stateless LLM judge & Not decoupled & No \\
Euler \citep{chen2026} & Contracts \& obligations & Event DAG; lease \& fork & Alt.\ routes \& relations & Receipt reconciliation & Not decoupled & No \\
RMA \citep{zhao2026rmav2} & Memory entries & Memory links; ad-hoc & Iterative refinement & Role-based review & Not decoupled & No \\
AI Co-Math. \citep{zheng2026comathematician} & Workspace files & File refs; ad-hoc & Exploration logs & Proof checking & Not decoupled & No \\
\textbf{SEEK-MATH} & \textbf{4-family (Asset, Declaration, Idea, Plan)} & \textbf{Typed DAG; stale flags} & \textbf{Counterex.-first; typed} & \textbf{Version-scoped ($\neq$ truth)} & \textbf{Interface/impl.\ policy} & \textbf{Shared record + Library reuse} \\
\bottomrule
\end{tabularx}
\end{table}

\section{Discussion and Conclusion}
\label{sec:discussion}
\label{sec:conclusion}

Returning to our opening question, two case studies show researchers working with existing AI agents sustaining multi-week research while keeping project state and revision rules outside individual chats. In Case~1, human-guided exploration across four cumulative goal stages produced a researcher-verified 59-page classification of collapsing constant-scalar-curvature LCF manifolds in dimensions~3 and~4, whereas a provisional ordinary-Codex replay left global claims conditional. In Case~2, two collaborators running SEEK-MATH over 32 days obtained agent-verified proofs (under human audit) of a new $\alpha$-Einstein existence theorem via an elliptic route and a flow-with-surgery route reusing elliptic results.

The evidence also carries clear limits. First, both cases involved a small number of researchers, the only collaboration passed work sequentially between two people, and we have not run a controlled user study. Second, without controlled ablations, we cannot separate the contribution of the SEEK-MATH harness from the reasoning strength of the underlying models. Case~1's ordinary-Codex replay offers partial, case-specific evidence on state loss rather than controlled attribution. Third, automated verifier checks do not replace independent human refereeing, especially when provers and verifiers share model blind spots or training-data exposure. Fourth, weeks-long runs have substantial token costs that we have not yet benchmarked against researcher time saved.

Two of these limits motivate the most important next step: a benchmark for long-term scientific (mathematical) discovery. As discussed above, separating model capability from the harness advantage requires proofs that are not publicly available, are known to be true, and span weeks of work. Related benchmarks exist for single theorems or lemmas \cite{abouzaid2026firstproof,abouzaid2026firstproof2}.
Within mathematics, verification stages can be coupled to formal proof assistants such as Lean, and specialized external provers or search agents can plug into individual workflow stages. Beyond mathematics, the same ontology and orchestration rules, with
persistent objects, versioned verification, and change-impact tracing,
can be instantiated for other research domains.

\bibliographystyle{plainnat}
\bibliography{references,references_v2}

\clearpage
\appendix

This appendix gives the precise definitions behind Sections~\ref{sec:principles}
and~\ref{sec:implementation}. Appendix~\ref{app:schema} describes what the
record of a project contains. Appendix~\ref{app:policies} describes the default
rules that change it, in the order a result meets them: it is chosen as a
target, attempted, checked and accepted, possibly revised, and finally handed
on to the next session or collaborator.

\section{Research Objects: Full Schema}
\label{app:schema}

Section~\ref{sec:principles} introduced four families of research objects and
illustrated them on a running example. In brief, an Asset holds a
mathematical statement and, once one exists, its proof; a Declaration fixes a
definition, assumption, or convention; an Idea records a possible direction
before any attempt is made; and a Plan records one attempt on a target,
ending in an argument or an obstruction. Table~\ref{tab:objects-full} lists the
full set of types and states in each family. The family of an object fixes its
mathematical role. Its state, its place in the work queue, and the evidence for
it are recorded separately, so that, for example, a lemma can have a succeeded
Plan and still be a draft.

\begin{table}[!htbp]
\centering\small
\caption{Object families, their types, and their states.}
\label{tab:objects-full}
\begin{tabularx}{\linewidth}{@{}>{\raggedright\arraybackslash}p{0.15\linewidth}>{\raggedright\arraybackslash}X>{\raggedright\arraybackslash}p{0.28\linewidth}@{}}
\toprule
Family & Content and representative types & States \\
\midrule
Asset & Theorem, lemma, proposition, conjecture, example, or construction, with a statement, prerequisites, and supporting material & draft, approved, deprecated, archived \\
Declaration & Definition, assumption, or convention & draft, approved, deprecated, archived \\
Idea & Approach, question, observation, test case, risk, or tentative conjecture & draft, resolved, obstructed, refuted, archived \\
Plan & A concrete attempt on a target Asset, with steps and an outcome & pending, succeeded, failed, abandoned, superseded \\
\bottomrule
\end{tabularx}
\end{table}

Objects are connected by the nine typed relations of
Figure~\ref{fig:ontology}. Each relation is stored on one object and names
another; Table~\ref{tab:relations-full} gives the direction and meaning of
each. Reverse views, such as all the results that use a given lemma, are
computed from these stored links. This is how the tracing of
Section~\ref{sec:integration} finds the uses of a revised statement.

\begin{table}[!htbp]
\centering\small
\caption{Typed relations. The source object stores the link and names the
target.}
\label{tab:relations-full}
\begin{tabularx}{\linewidth}{@{}>{\raggedright\arraybackslash}p{0.21\linewidth}>{\raggedright\arraybackslash}p{0.27\linewidth}>{\raggedright\arraybackslash}X@{}}
\toprule
Relation & Source $\rightarrow$ target & Meaning \\
\midrule
\code{depends\_on} & Asset $\rightarrow$ Asset, or Declaration $\rightarrow$ Declaration & A result or definition uses another as a prerequisite. \\
\code{uses\_definitions} & Asset $\rightarrow$ Declaration & A result uses a definition, assumption, or convention. \\
\code{related\_assets} & Idea $\rightarrow$ Asset & An idea concerns the named result or target. \\
\code{target\_asset} & Plan $\rightarrow$ Asset & An attempt addresses this target. \\
\code{inspired\_by} & Plan $\rightarrow$ Idea & An attempt develops an earlier idea. \\
\code{adapts} & Plan $\rightarrow$ Asset & An attempt adapts an existing proof. \\
\code{refutes} & Asset $\rightarrow$ Asset & A counterexample refutes a stated claim. \\
\code{serves} & Asset $\rightarrow$ Asset & A conjecture serves a larger goal. \\
\code{derived\_from} & Asset or Declaration $\rightarrow$ Library entry of the same kind & A local result or definition records the Library entry it was taken from. \\
\bottomrule
\end{tabularx}
\end{table}

\paragraph{The Library.}
Results taken from the literature are kept in a Library, outside the project's
own objects. Each entry keeps its statement, prerequisites, and source. Entries
imported as a package are version-pinned, read-only, and accepted as a whole;
entries extracted from papers or notes stay editable, are checked against
their sources one by one, and return to unchecked if edited. When a project uses a Library entry, it receives a new draft Asset or
Declaration linked to the entry by \code{derived\_from}. Local changes
therefore never alter the original, and every use must still check that the
entry's hypotheses hold in the new argument. In Case~2, 682 Library results
entered the project this way.

\paragraph{Supporting records.}
Several further kinds of record describe objects without being objects
themselves. A \emph{verdict} names the proof version a verifier examined and
gives its assessment. An \emph{approval} binds acceptance to digests of a
result's statement and content, with a timestamp and the available source and
actor information; it does not store the full checking policy that was in
force. A \emph{handoff} records unfinished work and pending decisions at the
end of a session. These are the records that the rules in
Appendix~\ref{app:policies} read and write. A \emph{study mark}, finally,
records which version of a result a researcher has studied in the teaching
chat (Section~\ref{sec:sharing}). It stays on that researcher's machine, no
agent can set it, and it never changes a result's standing.

\section{Default Orchestration Rules}
\label{app:policies}

Section~\ref{sec:implementation} described the orchestration in general terms.
This appendix gives its default rules, following one result from the moment it
is chosen as a target to the moment the work on it is handed on. Every limit
below can be changed in the project settings, which together make up the
project's policy.

\subsection{Choosing a Target}

A project starts from a contract that records the research question, its
scope, the intended contribution, and the required results. Unless the
involvement setting is autonomous, the researcher accepts this contract before
any proof work begins. Before choosing a target, the controller checks that the
target's declared prerequisites exist and form no cycle. A missing reference
must be resolved first, and a cycle blocks progress along it. Results imported
from the Library remain sourced inputs and are never silently promoted to
established local results.

\subsection{Attempting a Target}

Before a target is attempted, a counterexample search may run. The search is
deliberately small, with a bounded number of rounds and candidates. Each
candidate is checked against the hypotheses and against the claimed failure of
the conclusion. A candidate that survives must be verified separately before
the target can be retired. A search that finds nothing records the directions
it tried and how far it went, and does not establish that the target is true.

A Plan then attempts the target and records either an argument or the
obstruction it met. When the Plan yields a proof, the verifier examines how
the proof uses its assumptions and earlier results, with particular attention to quantifiers,
degenerate cases, and steps that rest on unjustified assertions. It reports
gaps rather than repairing them, and a rejected proof becomes an obstruction
available to the next attempt.

Attempts are bounded in two ways. After a set number of failed Plans or rejected proofs
since the last change of direction, the controller asks the researcher how to
proceed; if no answer comes, the policy either allows one more approach or
sets the target aside. In an autonomous run, no one is asked, and the agent
itself gives the target more attempts or sets it aside. Across the whole project, each executed Plan and each
search round uses one attempt from a fixed budget, and each run has a time
limit. When only targets that have been set aside remain, a limited number of
automatic goal reassessments may add
weaker statements, special cases, or new routes, while the original
requirements stay in place. Extensions of the required results, whether made
by the researcher (as in Case~1) or by a rule the researcher has enabled for
long-horizon work (as in Case~2), do not count toward this limit.

\subsection{Checking and Accepting a Result}

When an attempt produces a proof, two settings decide what happens next. The
\emph{involvement} setting decides which decisions need the researcher: it can
require review of everything, allow routine categories to be approved by rule,
or let work proceed autonomously, which is the default. In an autonomous
run, every category is approved by rule, subject to the conditions below.
When the setting approves only routine categories by rule, the routine
categories are by default proofs, supporting results, citations, and
definitions, while
counterexamples, construction specifications, and project goals need the
researcher unless explicitly opted in. The \emph{preset} decides how much checking happens.
Table~\ref{tab:presets} compares the two presets.

\begin{table}[!htbp]
\centering\small
\caption{Defaults in the two presets. Each choice can also be set on its own.}
\label{tab:presets}
\begin{tabularx}{\linewidth}{@{}>{\raggedright\arraybackslash}X>{\raggedright\arraybackslash}p{0.28\linewidth}>{\raggedright\arraybackslash}p{0.27\linewidth}@{}}
\toprule
Setting & Careful (default) & Fast \\
\midrule
Counterexample search before proving & Every result & Main results only \\
Checking written proofs & Independent agent & No separate check \\
Agreement on definitions & Before proof work on main results & At the end \\
Change to a statement used elsewhere & Affected approved results return to draft & Affected results keep approval but may be flagged for rechecking \\
Checking material extracted from papers or notes & Independent agent & No automatic check \\
\bottomrule
\end{tabularx}
\end{table}

When approval by rule is enabled for an ordinary proof, three conditions must
hold. There must be either a succeeded Plan or a confirmed independent check
that matches the exact proof and statement. The statements the proof relies
on, including the Declarations it uses, must be unchanged. And its
prerequisite Assets must themselves be approved. Under Careful, a proof
produced by a Plan also needs an independent confirmation. If the researcher
chooses to check proofs personally, approval by rule is switched off. Because
an approval record does not store the policy in force when it was made, an
approved result means accepted under the settings of the time, not a fixed
level of review.

\subsection{Revising an Accepted Result}

An approval is bound to the content it accepted. If that content changes, the
approval no longer matches and the result returns to draft. If the change is
to an approved statement or Declaration, the controller also follows the
stored \code{depends\_on} and \code{uses\_definitions} links to the results
that use it. Under Careful, approved results among them return to draft.
Under Fast, they keep their approval, and they and any drafts with written
proofs are flagged for rechecking. A change to an unapproved prerequisite does
not trigger this tracing, since nothing was yet relying on it as accepted.

Tracing reaches only declared links. A maintenance step scans the text of the
record for mentions of other objects and suggests links that may be missing,
but it is a heuristic. No rule checks whether an unrecorded dependency exists,
or whether a downstream use really satisfies a revised hypothesis; that
remains mathematical work for an agent or the researcher.

\subsection{Handing On the Work}
\label{app:sharing}

When a session ends, a handoff records where work stopped and what remains
open, and the next session starts from the stored record. Several researchers
can share one project in the same way. Each runs a local controller and agent,
and Git carries committed objects, approvals, and handoffs between their
copies. Before work is shared, the controller checks records, declared
dependencies, and approval consistency. Sharing requires the researcher's
confirmation, and conflicting edits stop synchronization for resolution
rather than being overwritten.

Some state is deliberately kept local: session locks, attempt counters,
pending recheck flags, and personal study marks. Two collaborators can
therefore share the same committed results while seeing different review
obligations on their own copies. This was the setting of Case~2, in which two
collaborators alternated on one project for 32 days.

\end{document}